%% file: VDGS-main.tex
\PassOptionsToPackage{table}{xcolor}
\documentclass{article}
\usepackage[OT1]{fontenc}

\usepackage{iclr2027_conference,times}
\usepackage{amsmath,amssymb,bm}
\usepackage{graphicx}
\usepackage{booktabs}
\usepackage{longtable}
\usepackage[table]{xcolor}
\usepackage{placeins}
\usepackage{float}
\definecolor{VDGSRow}{HTML}{EEF4FA}
\usepackage{hyperref}
\usepackage{url}
\newcommand{\VDGSTitle}{VDGS: Improving Fidelity in Fast 3D Gaussian Splatting Training via Virtual Densification}
\hypersetup{
  hidelinks,
  pdftitle={\VDGSTitle},
  pdfauthor={Xiaobin Deng, Changyu Diao, Min Li, Duanqing Xu}
}

\iclrfinalcopy
\title{\raggedright\hyphenpenalty=10000\VDGSTitle}
\author{%
  Xiaobin Deng\quad Changyu Diao\thanks{Corresponding authors.}\quad
  Min Li\quad Duanqing Xu\footnotemark[1]\\
  \normalfont Zhejiang University
}

\begin{document}
\maketitle
\input{sections/abstract}
\input{sections/01_introduction}
\input{sections/02_related_work}
\input{sections/03_method}
\input{sections/04_experiments}
\input{sections/05_conclusion}
\clearpage
\input{sections/statements}

\bibliography{VDGS-main}
\bibliographystyle{iclr2027_conference}
\clearpage
\appendix
\input{sections/appendix}
\clearpage
\raggedbottom
\input{sections/appendix_rebuttal}
\clearpage
\input{sections/appendix_results}

\end{document}

%% file: sections/abstract.tex
\begin{abstract}
Fast 3D Gaussian Splatting training must improve fidelity with limited densification.
Existing candidate criteria often aggregate gradients or errors at the parent level. Averages over visible views hide how often a Gaussian is seen, and pooling responses over the parent obscures differences between the two sides of a proposed split.
We propose VDGS, based on Virtual Densification (VD), to rank candidate splits before creating children.
Parent gradient statistics first nominate candidates; the prescribed split geometry then partitions their pixelwise backward signals into two virtual child domains.
VDGS combines the activity on both sides with the difference in their net gradient directions. It accumulates these scores across views to decide which parents to split.
It reuses the regular backward pass without temporary children or trial training.
We compare methods under matched growth budgets on nine Mip-NeRF 360 scenes, averaging runs within each scene. Full VDGS gains \textbf{0.45\,dB in mean PSNR} over direct AbsGS, with higher SSIM and lower LPIPS.
\par\noindent\textbf{Project page:}~\url{https://xiaobin2001.github.io/VDGS-Web/}
\end{abstract}

%% file: sections/01_introduction.tex
\section{Introduction}

3D Gaussian Splatting (3DGS)~\citep{kerbl20233d} grows a sparse initialization into a dense representation during training.
Additional Gaussians capture finer details but increase cost, so time-sensitive reconstruction limits densification.
Every low-value expansion then consumes a scarce slot, making growth allocation central to fast training.

Prior work selects densification candidates using parent gradients, reconstruction errors, edge responses, and cross-view statistics. These signals locate unresolved optimization pressure, but a large gradient or error does not establish whether a particular expansion can use its new parameters to resolve that demand.
Pooling responses over the parent hides how they are distributed between the two potential children. Two parents can also have the same mean activity when visible even if one is seen in many more training views.
We ask whether cross-view support and responses on both sides of a prescribed split can guide this allocation before splitting.

Under strong parent-level pressure, two potential child domains may have different or conflicting demands. A single parent struggles to satisfy both, whereas separate children can respond independently.
We therefore propose VDGS, centered on Virtual Densification (VD). Parent statistics first nominate high-demand Gaussians; VD then evaluates each prescribed split by projecting its hypothetical child centers, partitioning the parent's covered pixels into virtual domains, and aggregating gradient evidence on both sides.
A score combines two-sided activity with net-gradient direction differences. Accumulating scores over the selection window lets both response strength and cross-view frequency influence slot allocation.
Figure~\ref{fig:vdgs_intro} contrasts split potential under equal parent demand and illustrates virtual evaluation. VD ranks candidate splits using the normal backward pass, without creating children or running trial training.

\input{figures/intro}

On Mip-NeRF 360, full VDGS takes 1.75 minutes on average and achieves higher PSNR and SSIM than accelerated 3DGS (3DGS-Accel). It also improves quality over FastGS at a similar training time.
Under a common candidate pipeline, LAS operator, budget schedule, and capacity ceiling, the two-sided score improves SSIM and LPIPS over parent scores. Window accumulation improves quality further.

\begin{samepage}
Our main contributions are:
\begin{itemize}
\item A ranking principle based on both sides of a prescribed split and their accumulated cross-view evidence.
\item A lightweight VD probe that scores two-sided activity and direction from split geometry without temporary children.
\item A low-budget system with favorable quality and training time, supported by controlled tests of two-sided scoring and window accumulation.
\end{itemize}
\end{samepage}

%% file: figures/intro.tex
\begin{figure}[!t]
  \centering
  \includegraphics[width=\linewidth]{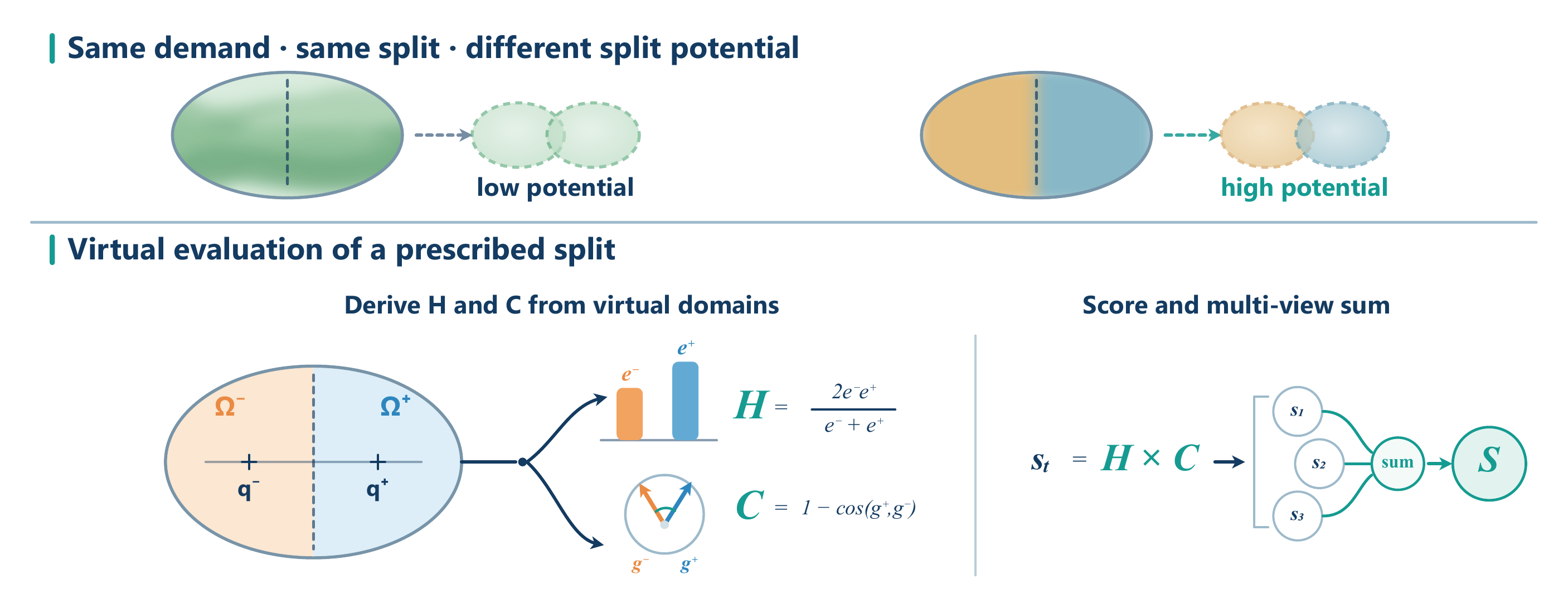}
  \caption{\textbf{VDGS insight and virtual evaluation.} Top: Equal parent demand and the same prescribed split can yield different split potential. Bottom: Projected hypothetical child centers define two virtual domains; their activity $H$ and net-direction difference $C$ give $s_t=HC$, which is aggregated across views for ranking. Colors indicate response differences, dashed outlines prospective children, and scores the real parent's backward contributions.}
  \label{fig:vdgs_intro}
\end{figure}

%% file: sections/02_related_work.tex
\section{Related Work}
\label{sec:related_work}

\paragraph{Gaussian representation and rendering.}
3DGS~\citep{kerbl20233d} combines an explicit Gaussian representation, differentiable rasterization, and adaptive density control to achieve high-quality real-time novel-view synthesis.
Mip-Splatting~\citep{yu2024mip} suppresses aliasing with 3D smoothing and 2D filtering; Scaffold-GS~\citep{lu2024scaffold} organizes view-dependent Gaussians through neural anchors; and Speedy-Splat~\citep{hanson2025speedy} improves rendering efficiency through tighter rasterization bounds and sparse primitives.

\paragraph{Densification and pruning.}
For a given resolution and training setup, both the number of Gaussians and their growth trajectory strongly affect training cost.
Pixel-GS~\citep{zhang2024pixel}, AbsGS~\citep{ye2024absgs}, and ReAct-GS~\citep{cheng2025react} improve densification statistics through pixel-coverage weighting, absolute pixelwise gradients, and rendering-contribution weighting, respectively. FDS-GS~\citep{zeng2025fds} relates density and scale reparameterization to local frequency; Perceptual-GS~\citep{zhou2025perceptual} and ImprovedGS~\citep{deng2025improved} guide growth using perceptual sensitivity and image edges, respectively.
MCMC-3DGS~\citep{kheradmand2024mcmc} adjusts primitive configurations through sampling and relocation.
For pruning, LightGaussian~\citep{fan2024lightgaussian} selects primitives by contribution score, while Compact-3DGS~\citep{lee2024compact}, MaskGaussian~\citep{liu2025maskgaussian}, and GNS~\citep{deng2025gns} obtain compact representations through learnable masking, existence probabilities, and sparse competition in native opacity, respectively.
PCGS~\citep{li2026pcgs} uses patch-level reconstruction errors to guide densification under a dynamic budget (Appendix Table~\ref{tab:vdgs-pcgs}).
VDGS ranks possible splits when each growth update has a fixed budget.

\paragraph{Fast training.}
Taming-3DGS~\citep{mallick2024taming} combines budgeted growth with efficient backpropagation, while Faster-GS~\citep{hahlbohm2026faster} optimizes training execution and memory access. DashGaussian~\citep{chen2025dash} jointly schedules image resolution and Gaussian growth, and Turbo-GS~\citep{dhiman2026turbo} combines sparse-pixel rendering with convergence-aware budget scheduling.
Mini-Splatting~\citep{fang2024mini} and Mini-Splatting2~\citep{fang2026mini2} progress from spatial reorganization and simplification to rapid early growth and visibility-based culling. FastGS~\citep{ren2026fast} coordinates densification and pruning using high-error pixels across views, while SAD-GS~\citep{lyu2026sad} selects subdivision axes and child counts according to the match between projected scale and image frequency.
These methods reduce training cost through execution and structural changes; VDGS targets quality within a fast-training setup by improving the use of a limited densification budget.

\paragraph{Split utility and budget allocation.}
SteepGS~\citep{wang2025steep} evaluates local descent potential using a second-order split matrix and creates children along the selected direction. AdpSplit~\citep{lee2026adpsplit} adapts children to error regions.
LeGS~\citep{ning2026legs} executes structural actions, evaluates their descendant primitives, and accumulates rewards to train an online decision policy.
GDAGS~\citep{zhou2026gdags} and DC4GS~\citep{jeong2025dc4gs} use gradient-direction coherence within the parent domain to assist densification; DC4GS also compares directional conflict within subdomains to determine split positions.
VDGS fixes the LAS geometry under evaluation, measures activity support and differences in net response between its prescribed sides from the real parent's backward signals, and allocates growth slots according to the coverage of this evidence across sampled views.

%% file: sections/03_method.tex
\section{Method}

VDGS separates parent-demand nomination from split evaluation. Absolute position gradients nominate candidates; prescribed split geometry defines two virtual receiving domains, whose backward evidence is accumulated for budgeted split decisions.

\subsection{Representation, optimization demand, and split operator}
\label{sec:vdgs-method-1}

\paragraph{Gaussian representation and densification.}
3DGS represents a scene using Gaussians with independent centers $\boldsymbol\mu_i$, covariances $\Sigma_i=R_i\operatorname{diag}(\boldsymbol\sigma_i^2)R_i^\top$, opacities $o_i$, and spherical-harmonic colors. Here $R_i$ is the rotation, $\boldsymbol\sigma_i$ contains principal-axis scales, and $\operatorname{diag}$ forms a diagonal matrix from their squares.
Projected Gaussians are composited front to back; pixelwise opacity and transmittance determine each color contribution, and the remaining transmittance composites the background.

For pixel $\mathbf p$, let $\mathcal N(\mathbf p)$ be the contributing Gaussians and $j\prec i$ mean that $j$ precedes $i$ in depth. $\alpha_i(\mathbf p)$ is the opacity response determined by $o_i$ and the projected 2D Gaussian, $T_i(\mathbf p)$ the incoming transmittance, and $\mathbf c_i$ the view-dependent color. With background transmittance $T_{\mathrm{bg}}$ and color $\mathbf c_{\mathrm{bg}}$, the rendered color is

\begin{equation}
\label{eq:vdgs-1}
\widehat{\mathbf I}(\mathbf p)
=\sum_{i\in\mathcal N(\mathbf p)}T_i(\mathbf p)\alpha_i(\mathbf p)\mathbf c_i
+T_{\mathrm{bg}}(\mathbf p)\mathbf c_{\mathrm{bg}},\qquad
T_i(\mathbf p)=\prod_{j\prec i}[1-\alpha_j(\mathbf p)].
\end{equation}

New Gaussians add independent local capacity; under a constrained budget, densification must place it where representation is insufficient.

\paragraph{Locating demand with absolute gradients.}
Position gradients locate adjustment demand, but opposing pixels can cancel at the parent level. Following AbsGS~\citep{ye2024absgs}, we take componentwise absolute pixel gradients before summation and measure the resulting vector norm as activity.

Let $\mathbf u_{i,t,p}\in\mathbb R^2$ be pixel $p$'s reconstruction-loss gradient contribution to Gaussian $i$'s screen-position channel at iteration $t$, expressed in normalized image coordinates. $\mathcal P_{i,t}$ contains pixels contributing to the parent's backward sum; $|\cdot|$ is componentwise absolute value and $\|\cdot\|_2$ the Euclidean norm. Single-view activity is

\begin{equation}
\label{eq:vdgs-2}
d_{i,t}=\left\|\sum_{p\in\mathcal P_{i,t}}|\mathbf u_{i,t,p}|\right\|_2.
\end{equation}

Between adjacent densification events, a window's visible-view mean activity determines eligibility. If eligible candidates exceed the cap, accumulated activity weights sampling without replacement; otherwise all remain (Appendix~\ref{app:vdgs-nomination}). VD then examines their activity on both sides of a prescribed split.

\paragraph{Choosing an operator with explicit split geometry.}
The original 3DGS clone overlaps its parent, while random splitting needs a fixed draw to evaluate a particular split in advance. We use ImprovedGS Long-Axis Split (LAS)~\citep{deng2025improved}, which places child centers symmetrically along the longest parent axis and shrinks their scales, giving each parent a predictable split geometry.

Let $k_i=\arg\max_k\sigma_{i,k}$ index the longest scale axis, $\mathbf e_{k_i}$ be its coordinate basis vector, and $\delta$ be a dimensionless split-distance parameter with $0<\delta<1$.
The two child centers $\boldsymbol\mu_i^+$ and $\boldsymbol\mu_i^-$ lie on opposite sides of this axis:

\begin{equation}
\label{eq:vdgs-3}
\boldsymbol\mu_i^{\pm}
=\boldsymbol\mu_i\pm3\delta\sigma_{i,k_i}R_i\mathbf e_{k_i}.
\end{equation}

The child scale on the split axis is multiplied by $1-\delta$ and the other scales by $\sqrt{1-\delta^2}$. VD evaluates this prescribed split. We fix the axis index at nomination and use the current parent parameters when evaluating and performing the split. Other child rules appear in Appendix~\ref{app:vdgs-selection}.

\subsection{Virtual Densification: split-aligned utility evaluation}
\label{sec:vdgs-method-2}

VD evaluates whether both sides of a prescribed split have sufficient activity and different net responses. It partitions parent pixel evidence into two virtual domains and scores their activity and directional difference.

\paragraph{Constructing virtual receiving domains.}
Projected hypothetical child centers partition the parent's pixelwise contributions by proximity, exposing demand associated with each prospective child location.

At sampled iteration $t$, Eq.~\eqref{eq:vdgs-3} projects to $\mathbf q_{i,t}^{+}$ and $\mathbf q_{i,t}^{-}$. Their midpoint is $\mathbf m_{i,t}$, the half-displacement from negative to positive is $\boldsymbol\Delta_{i,t}$, and their perpendicular bisector partitions pixels into $\Omega_{i,t}^{+}$ and $\Omega_{i,t}^{-}$, assigning ties to the positive side:

\begin{equation}
\label{eq:vdgs-4}
\begin{aligned}
\mathbf m_{i,t}&=\tfrac12(\mathbf q_{i,t}^{+}+\mathbf q_{i,t}^{-}),\qquad
\boldsymbol\Delta_{i,t}=\tfrac12(\mathbf q_{i,t}^{+}-\mathbf q_{i,t}^{-}),\\
\Omega_{i,t}^{+}&=\{\mathbf p\in\mathcal P_{i,t}:
(\mathbf p-\mathbf m_{i,t})^\top\boldsymbol\Delta_{i,t}\geq0\},\qquad
\Omega_{i,t}^{-}=\mathcal P_{i,t}\setminus\Omega_{i,t}^{+}.
\end{aligned}
\end{equation}

The view-dependent boundary follows updated parent parameters and the axis index fixed at nomination; the partition applies to the real parent's backward contributions.

\paragraph{Retaining activity and net direction.}
Each domain retains a signed gradient sum for net response and a componentwise ABS sum for activity that could cancel. Let $\mathbf g_{i,t}^{\pm}$ and $\mathbf a_{i,t}^{\pm}$ be these vectors, and $e_{i,t}^{\pm}$ the norm of the ABS sum:

\begin{equation}
\label{eq:vdgs-5}
\mathbf g_{i,t}^{\pm}=\sum_{p\in\Omega_{i,t}^{\pm}}\mathbf u_{i,t,p},\qquad
\mathbf a_{i,t}^{\pm}=\sum_{p\in\Omega_{i,t}^{\pm}}|\mathbf u_{i,t,p}|,\qquad
e_{i,t}^{\pm}=\|\mathbf a_{i,t}^{\pm}\|_2.
\end{equation}

\paragraph{Direction differences supported by activity.}
We favor splits with activity on both sides and distinct net directions. One-sided activity offers little support for the other child, while angles alone could reward negligible gradients. An activity term $H$ measures two-sided support, a direction term $C$ compares net gradients, and $s=HC$ combines them.

$H$ is a harmonic mean constrained by the weaker side; $C$ is a cosine difference that grows with the angle. Suppressing $i,t$ and numerical stabilization (Appendix~\ref{app:vdgs-numerics}), for nonzero inputs we have

\begin{equation}
\label{eq:vdgs-6}
H=\frac{2e^{+}e^{-}}{e^{+}+e^{-}},\qquad
C=1-\frac{(\mathbf g^{+})^\top\mathbf g^{-}}
{\|\mathbf g^{+}\|_2\|\mathbf g^{-}\|_2},\qquad s=HC.
\end{equation}

For fixed $e^++e^-$, $H$ peaks when both sides are balanced and vanishes with either side's activity. $C$ equals $0$, $1$, and $2$ for aligned, orthogonal, and opposite net responses; near-zero denominators are handled in Appendix~\ref{app:vdgs-numerics}. Together, these terms distinguish one-sided demand, aligned two-sided responses, and active sides with differing responses, even at similar parent activity. This is a proxy for how the prescribed split could accommodate those demands independently.

\paragraph{Reusing the regular backward pass.}
Statistics are collected before parent-level gradient reduction using the regular forward and backward passes. Given parent signed and ABS totals, VDGS accumulates one side, recovers the other by subtraction, and computes $HC$ (Appendix~\ref{app:vdgs-four-components}).

\subsection{From sampled evidence to budgeted splits}
\label{sec:vdgs-method-3}

A single view reveals only its own optimization demand.
Nomination averages parent ABS activity over visible samples to find candidates with strong demand when observed. Final ranking instead retains the accumulated split evidence across the entire evaluation window, so frequency and evidence strength jointly determine the order.
Let $\mathcal W$ be the sampled iterations in the evaluation window. Candidate $i$ receives the window score

\begin{equation}
\label{eq:vdgs-7}
S_i=\sum_{t\in\mathcal W}s_{i,t}.
\end{equation}

Invisible samples, samples without activity on both sides, and samples with undefined net-gradient directions contribute zero.
Window accumulation lets both frequency and the two-sided response when visible affect ranking.
A candidate never observed has score zero and fails the validity condition. At least one valid sample is required to enter the $HC$ ranking.
Because 2D gradients from different views live in different projected coordinate systems, directions are compared within each view; only the resulting scalar scores are aggregated across views.

Nomination, evaluation, and submission proceed in order: at a densification event, parent-level demand from the preceding window nominates candidates; these candidates receive virtual evaluation in the following window and compete for splits at the next event.
The number of candidates is capped at a fixed multiple of the expected growth slots.
An external growth schedule supplies $K$ slots at the current event. VD allocates them using $S_i$ and the demand-protection and fill-in rules below. Each binary split adds one Gaussian net, while the underlying LAS operator and growth schedule remain unchanged.

Ranking by accumulated evidence can lower the priority of candidates with strong demand in a small number of visible views.
We therefore add demand protection and deficit filling alongside $HC$ ranking.
Using mean ABS activity saved at nomination, the protection rule first includes candidates exceeding a high-demand threshold, then fills remaining slots by $HC$ score and demand. All routes share the same $K$ slots.
The thresholds and selection order are specified in Appendix~\ref{app:vdgs-selection}.

Finally, selected candidates undergo LAS using their current parent parameters and the fixed axis. Children follow the base operator's initialization rules, while unselected parents continue training.

%% file: sections/04_experiments.tex
\section{Experiments}

\subsection{Experimental setup}
\label{sec:vdgs-setup}

\paragraph{Datasets and metrics.}
We report PSNR, SSIM~\citep{wang2004ssim}, LPIPS~\citep{zhang2018lpips}, and training time on nine Mip-NeRF 360~\citep{barron2022mipnerf360} scenes, Train and Truck from Tanks and Temples~\citep{knapitsch2017tanks}, and Playroom and Dr Johnson from Deep Blending~\citep{hedman2018deepblending}.
We use the 3DGS~\citep{kerbl20233d} $4\times$/$2\times$ downsampled outdoor/indoor Mip-NeRF 360 images and its provided versions of the other datasets.
Every eighth image by sorted filename is held out for testing. Methods share test views and image sizes; quality uses the original 3DGS evaluator, and dataset means weight scenes equally.

\paragraph{Complete methods and criterion comparisons.}
The main table compares complete systems: 3DGS-Accel, Taming-3DGS~\citep{mallick2024taming}, DashGaussian~\citep{chen2025dash}, Mini-Splatting2~\citep{fang2026mini2}, FastGS~\citep{ren2026fast}, SAD-GS~\citep{lyu2026sad}, and VDGS. These systems use their authors' original code.
Ranking criteria in Tables~\ref{tab:vdgs-criteria} and~\ref{tab:vdgs-conflict} are ported from their respective papers and code, with output differences below $10^{-7}$ on identical inputs.
Two low-budget Mip-NeRF 360 ablations test VDGS decisions. The first compares full densification pipelines against AbsGS~\citep{ye2024absgs}. The second uses a common nomination procedure to compare scores, visible-view means, window accumulation, and auxiliary budget rules against Parent ABS. Both use the same scene-wise budgets and growth schedule.

\paragraph{Training configuration.}
VDGS trains from SfM for 20K iterations on a black background using $0.8L_1+0.2(1-\mathrm{SSIM})$. The main system prunes 50\% with GNS~\citep{deng2025gns} after densification; both low-budget ablations disable GNS. All experiments use an RTX 4090 GPU with the data device set to GPU.

\subsection{Overall results and densification decisions}
\label{sec:vdgs-results}

\input{tables/main_results}

\paragraph{Reconstruction quality under fast training.}
Table~\ref{tab:vdgs-main} shows that VDGS reduces training time by approximately 81\%--86\% relative to 3DGS-Accel across the three datasets, while achieving higher PSNR and SSIM and similar LPIPS.
Compared with FastGS at a similar training time, VDGS improves PSNR, SSIM, and LPIPS on all three datasets.
SAD-GS achieves the lowest LPIPS on all three datasets and the shortest training time on Mip-NeRF 360 and Deep Blending, but has lower PSNR and SSIM than VDGS.
Overall, VDGS offers a favorable balance between quality and time in fast training.

\input{figures/qualitative}

\paragraph{Local details.}
Figure~\ref{fig:vdgs-qualitative} shows differences in details beyond the aggregate metrics.
On the brick wall in Garden, objects on the shelf in Room, vegetation in Train, and the edge of the hanging object in Playroom, VDGS and DashGaussian retain more complete local structure. Textures and edges are relatively blurred in FastGS, Mini-Splatting2, and Taming-3DGS, while SAD-GS shows more grainy artifacts.
Together with Table~\ref{tab:vdgs-main}, these visible details show that VDGS's fast-training quality is reflected in the rendered images.

\input{tables/criteria_results}

\paragraph{Densification decision comparison.}
The first ablation compares the 3DGS gradient, the AbsGS absolute gradient, the TamingGS criterion, the FastGS gate, the edge-aware sampling criterion (EAS) of ImprovedGS~\citep{deng2025improved}, and the complete VD decision pipeline.
The multi-view high-error pixel count of FastGS, the multi-view edge-weighted contributions of EAS, and the view and count terms in the combined importance of TamingGS each incorporate view coverage into their criteria.
SteepGS~\citep{wang2025steep} selects candidates by the minimum eigenvalue of a split matrix and splits along its associated eigenvector. This ablation retains its split geometry; the other configurations use LAS.

VDGS leads the other configurations in PSNR, SSIM, and LPIPS under the shared budgets and growth schedule in Table~\ref{tab:vdgs-criteria}.
Relative to AbsGS, PSNR rises from 27.22 to 27.67 dB, SSIM from 0.7822 to 0.8135, and LPIPS falls from 0.2830 to 0.2398. All three metrics improve in each of the nine scenes (Appendix Table~\ref{tab:vdgs-scenes-criteria}).
The full VDGS pipeline therefore allocates the limited growth slots more effectively. Appendix Table~\ref{tab:vdgs-support} examines the EAS weights and FastGS gate on Bicycle.
SteepGS has lower mean quality on all three metrics than 3DGS in this comparison and takes 2.86 minutes, versus 1.22 minutes for 3DGS.

\subsection{Two-sided scoring versus parent statistics}
\label{sec:vdgs-ablation}

To test the benefit of two-sided scoring over parent statistics, we compare Parent ABS, the GCR score used in the official GDAGS implementation~\citep{zhou2026gdags}, the DCC criterion of DC4GS~\citep{jeong2025dc4gs}, and mean $HC$ within a common candidate pipeline.
Let $A_{i,t}$ be the parent's single-view ABS activity, $G_{i,t}=\|\sum_p\mathbf u_{i,t,p}\|_2$ its signed-gradient norm, $\mathcal W_i^{\mathrm{vis}}$ the visible samples in the window, and $V_i=|\mathcal W_i^{\mathrm{vis}}|$; an overbar denotes the mean over visible samples.
GCR measures parent-level gradient cancellation using the ratio of signed to ABS activity and assigns the score
\begin{equation}
Q_i^{\mathrm{GCR}}=\bar G_i\bigl[0.8+25(1-r_i)^{15}\bigr],\qquad
r_i=\frac{\bar G_i+10^{-8}}{\bar A_i+10^{-8}}.
\end{equation}
DCC first computes $r_{i,t}$, the length of the mean direction of unit pixel gradients in each view, then combines directional conflict and parent activity as
\begin{equation}
Q_i^{\mathrm{DCC}}=\frac{1}{V_i}\sum_{t\in\mathcal W_i^{\mathrm{vis}}}(1-r_{i,t})A_{i,t}.
\end{equation}
Both criteria pool gradient evidence at the parent level. The same parent totals can arise when opposing responses occupy opposite LAS sides or are mixed within each side; their net responses differ after the prescribed split partitions the pixels. $HC$ retains this geometric distinction through two-sided activity $H$ and net-direction difference $C$. Parent scores average over visible samples. Mean $HC$ averages over samples with valid two-sided evidence.

\input{tables/conflict_results}

In Table~\ref{tab:vdgs-conflict}, the four scores give similar PSNR, while mean $HC$ obtains the highest SSIM (0.7972) and lowest LPIPS (0.2621).
GCR and DCC increase mean SSIM over Parent ABS from 0.7933 to 0.7940 and 0.7943, respectively; mean $HC$ reaches 0.7972. Its LPIPS of 0.2621 is also below GCR's 0.2656 and DCC's 0.2662.
Relative to Parent ABS, mean $HC$ improves SSIM and LPIPS in all nine scenes. Its mean LPIPS reduction is 0.0087 across the five outdoor scenes and 0.0022 across the four indoor scenes (Appendix Table~\ref{tab:vdgs-scenes-conflict}).
Two-sided $HC$ provides more effective candidate ranking in the detail-rich outdoor scenes. Mean $HC$ takes 1.33 minutes and Parent ABS takes 1.34 minutes.

With the DCC parent-ranking rule fixed, replacing LAS with the adaptive split rule of DC4GS (DCS) lowers mean PSNR by 0.22\,dB and increases mean LPIPS by 0.0088. Under the same scene-wise budgets, full VDGS improves on DCC + DCS by \textbf{0.47\,dB in PSNR} and 0.0323 in SSIM, lowers LPIPS by \textbf{0.0355}, and takes 83.90\,s versus 89.03\,s on average (Appendix Table~\ref{tab:vdgs-dcs}).

\subsection{Window accumulation and demand protection}
\label{sec:vdgs-aggregation}

We compare visible-sample averaging and window accumulation within the same two-window candidate pipeline. We test accumulated Parent ABS, $H$, $C$, and $HC$, then compare accumulated Parent ABS and $HC$ with both safeguards enabled.

\input{tables/aggregation_results}

Ranking nominated candidates by accumulated Parent ABS reaches 27.62 dB PSNR, 0.8128 SSIM, and 0.2416 LPIPS (Table~\ref{tab:vdgs-aggregation}). It outperforms the compared baselines in Table~\ref{tab:vdgs-criteria}, including direct AbsGS and EAS, on all three mean quality metrics.

With the same nomination and accumulation rules, $HC$ reaches 27.59 dB PSNR, 0.8137 SSIM, and 0.2389 LPIPS. Relative to accumulated Parent ABS, SSIM increases by 0.0009 and LPIPS decreases by 0.0027. LPIPS improves in eight of nine scenes. On Bicycle, SSIM increases by 0.0059 and LPIPS decreases by 0.0100. The mean LPIPS decrease is 0.0038 outdoors and 0.0012 indoors (Appendix Table~\ref{tab:vdgs-scenes-conflict}). Accumulated $HC$ takes 1.41 minutes, compared with 1.33 minutes for mean $HC$.

Under the same accumulation rule, $H$ alone gives nearly the same PSNR as $HC$, while adding $C$ raises SSIM from 0.8127 to 0.8137 and lowers LPIPS from 0.2412 to 0.2389. $C$ alone performs worse than either $H$ or $HC$, so activity supplies the main ranking signal and direction refines structural and perceptual quality.

In the per-scene ablation (Appendix Table~\ref{tab:vdgs-scenes-conflict}), demand protection and deficit filling raise Kitchen PSNR from 31.27 to 31.84 dB. Across the nine scenes, adding these rules also raises mean LPIPS from 0.2389 (Table~\ref{tab:vdgs-aggregation}) to 0.2398 (Table~\ref{tab:vdgs-criteria}).

With the same accumulation, protection, and filling rules, two-sided $HC$ raises mean PSNR by 0.02\,dB and SSIM by 0.0015 relative to accumulated Parent ABS. \textbf{LPIPS decreases in all nine scenes, by 0.0035 on average} and by 0.0125 on Bicycle (Appendix Table~\ref{tab:vdgs-guarded-scenes}).

\begin{table}[H]
\centering
\small
\setlength{\tabcolsep}{4pt}
\caption{\textbf{All-parent and two-window densification.} Nine-scene means under the same budgets. Both pipelines use $HC$, demand protection, deficit filling, and LAS. Peak probes count the largest pool of Gaussians under evaluation during a run.}
\label{tab:vdgs-flow-paired}
\begin{tabular}{lrrrrr}
\toprule
Pipeline & PSNR (dB) & SSIM & LPIPS & Time (s) & Peak probes \\
\midrule
All-parent scoring & 27.58 & 0.8111 & 0.2433 & 83.48 & 449,958 \\
Two-window scoring & 27.65 & 0.8134 & 0.2397 & 83.90 & 82,883 \\
\bottomrule
\end{tabular}
\end{table}

The two-window pipeline \textbf{reduces the mean peak number of probed parents by 81.6\%} and lowers mean LPIPS by 0.0036. Mean training times differ by 0.42\,s (Table~\ref{tab:vdgs-flow-paired}).

\newpage
\subsection{Sensitivity to split distance and probe schedule}
\label{sec:vdgs-sensitivity}
\input{tables/guarded_sensitivity}

\subsection{Peak training memory}
\label{sec:vdgs-memory}

\begin{table}[H]
\centering
\small
\setlength{\tabcolsep}{4pt}
\caption{\textbf{Peak GPU memory on nine Mip-NeRF 360 scenes.} All methods use the same growth schedule and scene-wise caps, with images on an RTX 4090.}
\label{tab:vdgs-vram}
\begin{tabular}{lrrrr}
\toprule
 & Direct AbsGS & Visible-mean Parent ABS & Mean $HC$ & Full VDGS \\
\midrule
Peak (GiB) & 1.715 & 1.730 & 1.725 & 1.752 \\
\bottomrule
\end{tabular}
\end{table}

The probe stores projected child centers and four gradient components for one side. We measure peak PyTorch allocation over the full training loop, including each model's rendering workload, evaluation, and saving. Full VDGS uses \textbf{21.84\,MiB (1.23\%)} more than visible-mean Parent ABS on average (Table~\ref{tab:vdgs-vram}).

\FloatBarrier

%% file: tables/main_results.tex
\begin{table}[H]
\centering
\setlength{\tabcolsep}{5pt}
\renewcommand{\arraystretch}{1.0}
\caption{Complete systems on 9/2/2 equally weighted scenes. Time is in minutes; bold marks the best quality per dataset and blue marks VDGS.}
\label{tab:vdgs-main}
\begin{tabular}{lrrrr}
\toprule
Method & PSNR$\uparrow$ & SSIM$\uparrow$ & LPIPS$\downarrow$ & Time$\downarrow$ \\
\midrule
\multicolumn{5}{c}{Mip-NeRF 360} \\
\midrule
3DGS-Accel & 27.59 & 0.8168 & 0.2163 & 10.46 \\
Taming-3DGS & 27.37 & 0.7969 & 0.2583 & 3.99 \\
DashGaussian & 27.71 & 0.8175 & 0.2216 & 3.71 \\
Mini-Splatting2 & 27.40 & 0.8213 & 0.2162 & 1.81 \\
FastGS & 27.53 & 0.7985 & 0.2620 & 1.73 \\
SAD-GS & 27.25 & 0.8214 & \textbf{0.1988} & 1.02 \\
\rowcolor{VDGSRow}
VDGS & \textbf{27.95} & \textbf{0.8274} & 0.2192 & 1.75 \\
\midrule
\multicolumn{5}{c}{Tanks and Temples} \\
\midrule
3DGS-Accel & 23.85 & 0.8538 & 0.1697 & 6.74 \\
Taming-3DGS & 24.06 & 0.8410 & 0.2050 & 2.36 \\
DashGaussian & 24.06 & 0.8511 & 0.1816 & 2.87 \\
Mini-Splatting2 & 23.22 & 0.8422 & 0.1855 & 1.27 \\
FastGS & 24.20 & 0.8429 & 0.2098 & 1.38 \\
SAD-GS & 23.61 & 0.8577 & \textbf{0.1469} & 1.59 \\
\rowcolor{VDGSRow}
VDGS & \textbf{24.39} & \textbf{0.8629} & 0.1698 & 1.25 \\
\midrule
\multicolumn{5}{c}{Deep Blending} \\
\midrule
3DGS-Accel & 29.86 & 0.9078 & 0.2423 & 8.63 \\
Taming-3DGS & 29.69 & 0.9030 & 0.2762 & 2.36 \\
DashGaussian & 30.18 & 0.9078 & 0.2518 & 2.34 \\
Mini-Splatting2 & 30.24 & 0.9132 & 0.2435 & 1.41 \\
FastGS & 30.17 & 0.9066 & 0.2716 & 1.28 \\
SAD-GS & 29.96 & 0.9109 & \textbf{0.2414} & 0.72 \\
\rowcolor{VDGSRow}
VDGS & \textbf{30.32} & \textbf{0.9142} & 0.2447 & 1.24 \\
\bottomrule
\end{tabular}
\end{table}

%% file: figures/qualitative.tex
\begin{figure}[H]
  \centering
  \includegraphics[width=\linewidth]{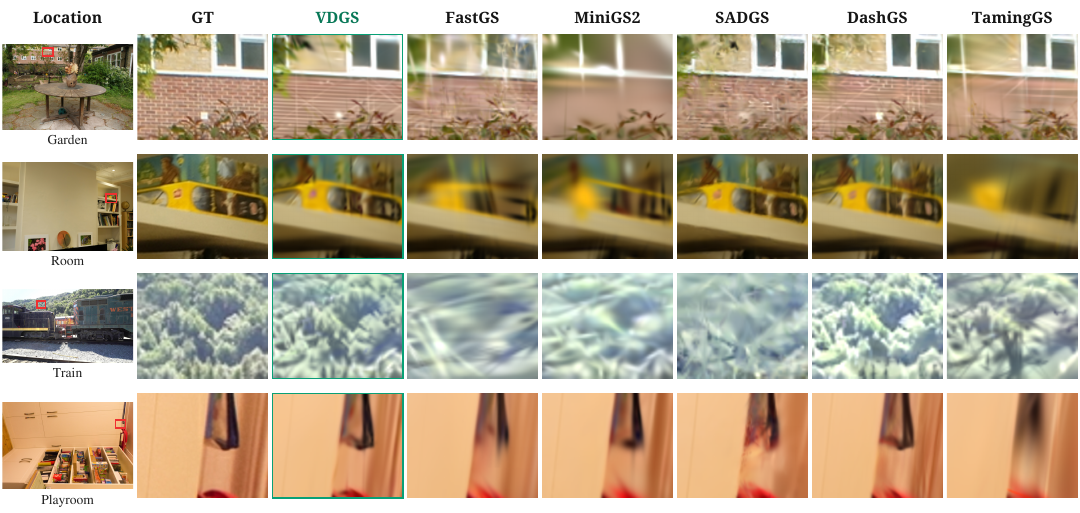}
  \caption{\textbf{Complete-system qualitative comparison.} Test-set examples from Garden, Room, Train, and Playroom use the same view and crop within each row, enlarged with bicubic interpolation. Red boxes locate crops; green borders highlight VDGS. MiniGS2, SADGS, DashGS, and TamingGS denote Mini-Splatting2, SAD-GS, DashGaussian, and Taming-3DGS.}
  \label{fig:vdgs-qualitative}
\end{figure}

%% file: tables/criteria_results.tex
\begin{table}[H]
\centering
\setlength{\tabcolsep}{5pt}
\renewcommand{\arraystretch}{1.12}
\caption{Low-budget densification decisions on nine Mip-NeRF 360 scenes. Time is in minutes. SteepGS uses its own split geometry and all others use LAS. Averaging all runs gives VDGS gains of 0.45\,dB in PSNR and 0.0313 in SSIM over direct AbsGS, and lowers LPIPS by 0.0434.}
\label{tab:vdgs-criteria}
\begin{tabular}{lrrrr}
\toprule
Method & PSNR$\uparrow$ & SSIM$\uparrow$ & LPIPS$\downarrow$ & Time$\downarrow$ \\
\midrule
SteepGS & 26.16 & 0.7369 & 0.3297 & 2.86 \\
\midrule
3DGS & 26.81 & 0.7561 & 0.3127 & 1.22 \\
TamingGS criterion & 27.33 & 0.7857 & 0.2772 & 1.58 \\
AbsGS & 27.22 & 0.7822 & 0.2830 & 1.29 \\
EAS & 27.52 & 0.8057 & 0.2455 & 1.52 \\
FastGS gate & 27.39 & 0.7899 & 0.2733 & 1.40 \\
\rowcolor{VDGSRow}
VDGS & \textbf{27.67} & \textbf{0.8135} & \textbf{0.2398} & 1.40 \\
\bottomrule
\end{tabular}
\end{table}

%% file: tables/conflict_results.tex
\begin{table}[H]
\centering
\setlength{\tabcolsep}{5pt}
\renewcommand{\arraystretch}{1.12}
\caption{Parent statistics versus two-sided scoring on nine Mip-NeRF 360 scenes. Parent scores use visible samples, and mean $HC$ uses valid two-sided samples. Time is in minutes.}
\label{tab:vdgs-conflict}
\begin{tabular}{lrrrr}
\toprule
Method & PSNR$\uparrow$ & SSIM$\uparrow$ & LPIPS$\downarrow$ & Time$\downarrow$ \\
\midrule
Parent ABS & 27.40 & 0.7933 & 0.2679 & 1.34 \\
GDAGS GCR & 27.40 & 0.7940 & 0.2656 & 1.36 \\
DC4GS DCC & \textbf{27.43} & 0.7943 & 0.2662 & 1.37 \\
\rowcolor{VDGSRow}
Mean $HC$ & 27.42 & \textbf{0.7972} & \textbf{0.2621} & 1.33 \\
\bottomrule
\end{tabular}
\end{table}

%% file: tables/aggregation_results.tex
\begin{table}[H]
\centering
\setlength{\tabcolsep}{5pt}
\renewcommand{\arraystretch}{1.12}
\caption{Window accumulation, protection, and filling on nine Mip-NeRF 360 scenes. The last two rows share demand protection and deficit filling. The Full VDGS reference was fixed before running the protected Parent ABS comparison. Bold marks the best quality in each group. Time is in minutes and includes per-window logging for protected Parent ABS.}
\label{tab:vdgs-aggregation}
\begin{tabular}{lrrrr}
\toprule
Method & PSNR$\uparrow$ & SSIM$\uparrow$ & LPIPS$\downarrow$ & Time$\downarrow$ \\
\midrule
Mean $HC$ & 27.42 & 0.7972 & 0.2621 & 1.33 \\
Accumulated Parent ABS & \textbf{27.62} & 0.8128 & 0.2416 & 1.44 \\
Accumulated $H$ & 27.60 & 0.8127 & 0.2412 & 1.40 \\
Accumulated $C$ & 26.71 & 0.7904 & 0.2602 & 1.44 \\
Accumulated $HC$ & 27.59 & \textbf{0.8137} & \textbf{0.2389} & 1.41 \\
\midrule
Accumulated Parent ABS + protection and filling & 27.63 & 0.8118 & 0.2431 & 1.43 \\
\rowcolor{VDGSRow}
Accumulated $HC$ + protection and filling & \textbf{27.65} & \textbf{0.8134} & \textbf{0.2397} & 1.40 \\
\bottomrule
\end{tabular}
\end{table}

%% file: tables/guarded_sensitivity.tex
\begin{table}[H]
\centering
\small
\setlength{\tabcolsep}{4pt}
\caption{\textbf{Sensitivity to LAS split distance.} We vary the ImprovedGS LAS parameter $\delta$~\citep{deng2025improved} (Eq.~\ref{eq:vdgs-3}) at a window of 100 iterations and stride 2. We average test views within each scene and weight outdoor Bicycle and Stump (600K each) and indoor Kitchen (450K) equally. Full VDGS and accumulated Parent ABS use demand protection and deficit filling, train for 20K iterations, stop growth at 12K, and disable GNS.}
\label{tab:vdgs-las-sensitivity}
\begin{tabular}{@{}rrrrrrr@{}}
\toprule
 & \multicolumn{3}{c}{Full VDGS} & \multicolumn{3}{c}{Parent ABS} \\
\cmidrule(lr){2-4}\cmidrule(lr){5-7}
LAS distance & PSNR (dB)$\uparrow$ & SSIM$\uparrow$ & LPIPS$\downarrow$ & PSNR (dB)$\uparrow$ & SSIM$\uparrow$ & LPIPS$\downarrow$ \\
\midrule
0.35 & 28.05 & 0.8276 & 0.2021 & 28.05 & 0.8247 & 0.2074 \\
0.45 & 28.04 & 0.8250 & 0.2042 & 27.98 & 0.8218 & 0.2091 \\
0.55 & 27.90 & 0.8184 & 0.2081 & 27.92 & 0.8163 & 0.2120 \\
\bottomrule
\end{tabular}
\par\medskip
\caption{\textbf{Sensitivity to the scoring window and probe stride.} We use the default $\delta=0.45$ and update the structure every 100 iterations. The 100-iteration window with stride 2 matches the center setting in Table~\ref{tab:vdgs-las-sensitivity}. Window and stride are measured in iterations. Probe counts are for nonempty windows.}
\label{tab:vdgs-probe-sensitivity}
\begin{tabular}{@{}rrrrrrrrr@{}}
\toprule
 &  &  & \multicolumn{3}{c}{Full VDGS} & \multicolumn{3}{c}{Parent ABS} \\
\cmidrule(lr){4-6}\cmidrule(lr){7-9}
Window & Stride & Probes & PSNR (dB)$\uparrow$ & SSIM$\uparrow$ & LPIPS$\downarrow$ & PSNR (dB)$\uparrow$ & SSIM$\uparrow$ & LPIPS$\downarrow$ \\
\midrule
100 & 2 & 50 & 28.04 & 0.8250 & 0.2042 & 27.98 & 0.8218 & 0.2091 \\
50 & 2 & 25 & 28.00 & 0.8247 & 0.2043 & 28.04 & 0.8219 & 0.2093 \\
50 & 1 & 50 & 28.03 & 0.8249 & 0.2041 & 28.03 & 0.8222 & 0.2089 \\
100 & 5 & 20 & 28.02 & 0.8242 & 0.2050 & 28.02 & 0.8204 & 0.2115 \\
\bottomrule
\end{tabular}
\end{table}

Full VDGS varies slightly more across LAS distances on all three metrics. Increasing $\delta$ from 0.35 to 0.55 raises mean LPIPS by 0.0059 for Full VDGS and 0.0046 for Parent ABS. At stride 2, shortening the scoring window from 100 to 50 iterations lowers mean Full VDGS PSNR by 0.04\,dB. Full VDGS has lower three-scene mean LPIPS at every tested distance and probe schedule.

%% file: sections/05_conclusion.tex
\section{Conclusion}

VDGS ranks prescribed splits under a limited growth budget by separating parent-demand nomination from virtual two-sided evaluation and accumulating response strength across views. The probe uses activity and net-gradient directions from regular backpropagation before creating children.
Complete-system comparisons show high PSNR and SSIM with a compact representation. In low-budget ablations, our two-window pipeline with accumulated parent ABS already improves substantially over direct AbsGS; two-sided scoring further improves SSIM and LPIPS, while demand protection and deficit filling recover PSNR.
With both safeguards enabled, the two-sided score lowers LPIPS in all nine Mip-NeRF 360 scenes.

%% file: sections/statements.tex
\subsection*{AI Use Statement}

Generative AI tools assisted with code writing, figure and table preparation, manuscript revision and English translation, and provided feedback on the method, ablation design, and interpretation of results.
The authors reviewed all AI-assisted work, checked the algorithm, experimental data, and manuscript claims, and take responsibility for the final content.

\subsection*{Ethics Statement}

This work studies 3D reconstruction on established benchmark datasets. We are not aware of ethical issues specific to the proposed method or its evaluation.

\subsection*{Reproducibility Statement}

Section~\ref{sec:vdgs-setup} describes training and evaluation, and Section~\ref{sec:vdgs-sensitivity} reports the sensitivity tests, and Section~\ref{sec:vdgs-memory} reports peak training memory. Appendix~\ref{sec:vdgs-implementation} gives the training procedure, numerical details, and hyperparameters. Appendix~\ref{app:vdgs-additional} gives the additional controlled comparisons. Appendix~\ref{sec:vdgs-supplementary-results} lists the per-scene results.

%% file: sections/appendix.tex
\section{Complete VDGS Procedure}
\label{sec:vdgs-implementation}

This section specifies candidate nomination, virtual evaluation, and budgeted submission.

\subsection{Growth events and slots}
VDGS trains for 20K iterations. In the main-table configuration, growth ends at 9K and GNS then prunes 50\% of Gaussians by 12K. In the ablations, growth continues to 12K, followed by training at a fixed capacity.
Structural events occur every 100 iterations, beginning at iteration 600. The last events for the main table and ablations are at iterations 8900 and 11900, respectively.
The growth budget follows the square-root progress curve of ImprovedGS~\citep{deng2025improved}, which provides the allowed total number of Gaussians $B_t$ at each structural event.
Subtracting the current count gives the available net growth slots $K$. One LAS replaces one parent with two children and thus adds one Gaussian net, consuming one slot per selected candidate.
No growth is submitted when no slots remain.

\subsection{Candidate nomination}
\label{app:vdgs-nomination}
The accumulated parent ABS norm over a window is divided by the visible count; existing parents that meet the densification threshold are eligible. Non-finite accumulated values are reset to zero.
The candidate cap is 16 times the expected growth deficit at the next structural event, rounded up. If fewer parents qualify, all are kept; otherwise candidates are sampled without replacement, weighted by accumulated ABS activity.
Eligibility uses mean activity, while sampling weights use accumulated activity.

At each structural event, VDGS first submits candidates evaluated during the previous window, then nominates the next group from existing parents retained after the structural update. Newly created children do not enter this nomination.
The first event only nominates candidates; no candidates are nominated for a final window that cannot be evaluated.
During the following 100 iterations, candidates are probed every two iterations, giving 50 samples in a typical complete window.
Nomination fixes the axis index from the largest of the three actual scales. Parent centers, scales, and rotations keep optimizing; probing and final submission use that index with the then-current parent parameters.

\subsection{Four components for one side}
\label{app:vdgs-four-components}
The probe uses the screen-position channel of the regular backward pass. Its horizontal and vertical components include $W/2$ and $H/2$ scaling, respectively, where $W,H$ are the image width and height.
For each candidate, VDGS additionally accumulates four components on the positive side: $(g_x^+,g_y^+,a_x^+,a_y^+)$.
The negative-side signed sum is recovered by subtracting the positive sum from the parent total. The negative-side ABS sum is recovered componentwise as $\max(\mathbf a^{\mathrm{parent}}-\mathbf a^+,0)$.
Directions are compared within each view, while single-view $HC$ scores are accumulated across views. Invalid or invisible samples contribute zero.

\subsection{Degenerate cases and numerical stabilization}
\label{app:vdgs-numerics}
Homogeneous projection of virtual child centers divides by clip-$w+10^{-7}$. Normalized horizontal coordinate $n$ is converted to pixels using $((n+1)W-1)/2$, and analogously for the vertical coordinate.
Quaternion normalization clamps the norm denominator below at $10^{-12}$.
If the two centers coincide exactly, Eq.~\eqref{eq:vdgs-4} assigns all pixels to the positive side and the negative side has zero evidence.

Let $u^\pm=\|\mathbf g^\pm\|_2$, retain $e^\pm$ as defined in the main text, and set $\epsilon=10^{-12}$.
The implemented numerical form is
\begin{equation}
H=\frac{2e^+e^-}{\max(e^++e^-,\epsilon)},\qquad
C=1-\operatorname{clip}\left(\frac{(\mathbf g^+)^\top\mathbf g^-}{\max(u^+u^-,\epsilon)},-1,1\right).
\end{equation}
$H$ requires $e^+,e^->\epsilon$, $C$ requires $u^+,u^->\epsilon$, and $HC$ requires both conditions.
Only finite scores are accumulated, along with the number of valid samples. A candidate needs at least one valid sample to enter the ordinary Top-$K$ ranking; a valid score of zero remains eligible.

\subsection{Demand protection and split submission}
\label{app:vdgs-selection}
Let $k$ be the smaller of the current slot count $K$ and candidate count. To estimate the protection threshold, we form a reference set of up to $k$ highest-scoring candidates with valid $HC$.
Let $D_i$ be the mean visible-sample ABS demand saved at nomination. We take natural logarithms of the finite positive demands in the reference set and use linearly interpolated quantiles $Q_{25},Q_{50},Q_{75}$ to define
\begin{equation}
\widehat\sigma=\frac{Q_{75}-Q_{25}}{2\Phi^{-1}(0.75)},\qquad
\tau=\exp(Q_{50}+2\widehat\sigma).
\end{equation}
Here $\Phi$ is the standard normal cumulative distribution function. If fewer than four values are available, we set $\tau=+\infty$.
From outside the reference set, we first take up to $k$ candidates with finite positive demand $D_i>\tau$, in descending order of $D_i$; this includes high-demand candidates with invalid $HC$. We then fill unselected slots in descending $HC$ order among valid candidates. Any remaining deficit is filled using other finite positive demands. The final selection may remain below budget.
Full VDGS uses both demand protection and deficit filling within the original slots, with a threshold coefficient of 2.
For Parent ABS with protection and filling in Table~\ref{tab:vdgs-aggregation}, a parent enters the ranking if it is visible in at least one sampled view. We divide its summed activity by the total number of probes in the window. Each score uses its own top-ranked eligible parents to set the threshold, then follows the protection and filling steps above.
Selected candidates are split according to the ImprovedGS LAS rules.
Each child inherits its parent's rotation and spherical-harmonic coefficients. Its opacity is 0.6 times its parent's.
Each iteration executes rendering and backward propagation, parameter update, reporting and saving, and then structural update, in that order.

\subsection{Inherited training parameters}
VDGS uses the ImprovedGS position learning-rate schedule, which is better suited to LAS splitting, and retains the official 3DGS settings for the other learning rates. All ablation configurations use the same learning-rate settings.
The ABS densification threshold for nomination is $3\times10^{-4}$, inherited from ImprovedGS. LAS split parameters and child initialization also follow ImprovedGS.

\FloatBarrier

%% file: sections/appendix_rebuttal.tex
\section{Additional Comparisons}
\label{app:vdgs-additional}

\subsection{Densification pipeline, split geometry, and scoring}

These Mip-NeRF 360 ablations use scene-wise caps of 300K--600K Gaussians, train for 20K iterations, end growth at 12K, and disable GNS. For Tables~\ref{tab:vdgs-flow-paired} and~\ref{tab:vdgs-dcs}, we average the runs for each scene and report the mean across the nine scenes. Training time includes split computation and excludes evaluation and PLY export.

Both pipelines in Table~\ref{tab:vdgs-flow-paired} probe every two iterations and update the structure every 100 iterations. The two-window pipeline limits the candidate count to 16 times the expected number of new Gaussians and uses visible-mean Parent ABS from the nomination window for protection. All-parent scoring estimates demand in the scoring window.

\begin{table}[H]
\centering
\small
\caption{\textbf{Parent selection and split geometry under shared budgets.} Results are nine-scene means. Final counts are within 306 Gaussians of the scene-wise caps. We timed each batch on the same RTX 4090.}
\label{tab:vdgs-dcs}
\begin{tabular}{lrrrr}
\toprule
Configuration & PSNR (dB) & SSIM & LPIPS & Time (s) \\
\midrule
DCC + LAS & 27.40 & 0.7940 & 0.2664 & 82.20 \\
DCC + DCS & 27.18 & 0.7812 & 0.2752 & 89.03 \\
Full VDGS & 27.65 & 0.8134 & 0.2397 & 83.90 \\
\bottomrule
\end{tabular}
\end{table}

Within the shared fast-training pipeline, both DCC variants use the same parent-ranking rule and set each child's opacity to 0.6 times its parent's. DCS fits the split position from regional gradients~\citep{jeong2025dc4gs}. With DCC fixed, DCS lowers mean PSNR by 0.22\,dB and adds 6.83\,s relative to LAS. Full VDGS changes scoring, slot allocation, and split geometry together. It improves all three quality metrics in all nine scenes and trains 5.13\,s faster on average than DCC + DCS.

\begin{table}[H]
\centering
\small
\caption{\textbf{Two-sided scoring with demand protection and deficit filling.} Each difference between the last two rows of Table~\ref{tab:vdgs-aggregation} ($HC$ minus Parent ABS) is computed from the unrounded scores on the same test views.}
\label{tab:vdgs-guarded-scenes}
\begin{tabular}{lrrr}
\toprule
Scene & $\Delta$PSNR (dB) & $\Delta$SSIM & $\Delta$LPIPS \\
\midrule
Bicycle  & $+0.04$ & $+0.0081$ & $-0.0125$ \\
Flowers  & $-0.05$ & $0.0000$ & $-0.0024$ \\
Garden   & $+0.02$ & $+0.0027$ & $-0.0055$ \\
Stump    & $+0.08$ & $+0.0010$ & $-0.0021$ \\
Treehill & $-0.05$ & $-0.0006$ & $-0.0015$ \\
Room     & $+0.02$ & $+0.0009$ & $-0.0039$ \\
Counter  & $+0.08$ & $+0.0010$ & $-0.0021$ \\
Kitchen  & $+0.06$ & $+0.0004$ & $-0.0001$ \\
Bonsai   & $-0.03$ & $+0.0004$ & $-0.0012$ \\
\bottomrule
\end{tabular}
\end{table}

\subsection{Baseline scoring and comparison with PCGS}

\begin{table}[H]
\centering
\small
\caption{EAS pixel weighting and FastGS gating on Bicycle. All configurations use LAS, a 600K Gaussian cap, 20K training iterations, and the same 25 test views.}
\label{tab:vdgs-support}
\begin{tabular}{lrrr}
\toprule
Configuration & PSNR (dB) & SSIM & LPIPS \\
\midrule
EAS, edge weights & 25.12 & 0.7406 & 0.2692 \\
EAS, uniform weights & 25.05 & 0.7416 & 0.2642 \\
\midrule
Direct AbsGS & 24.58 & 0.6938 & 0.3314 \\
FastGS, gate threshold 0 & 24.64 & 0.7017 & 0.3236 \\
FastGS, gate threshold 5 & 24.77 & 0.7067 & 0.3197 \\
\bottomrule
\end{tabular}
\end{table}

Using uniform EAS weights lowers PSNR by 0.07\,dB and LPIPS by 0.0050, and raises SSIM by 0.0010. The EAS score still depends on how often and how strongly each Gaussian contributes across views.

For each Gaussian, FastGS counts its contributions to high-error pixels across ten views. It thresholds the rounded-down mean count and ranks eligible parents by ABS. Thresholds 0 and 5 require at least 10 and 60 contributions, respectively. The default threshold of 5 improves all three metrics on Bicycle.

\begin{table}[H]
\centering
\small
\setlength{\tabcolsep}{3pt}
\caption{Reported quality, training time, and model size for PCGS and VDGS. PCGS uses an A6000 and VDGS an RTX 4090. PCGS reports SSIM and LPIPS to three decimal places and time to whole minutes~\citep[Tables 2--3]{li2026pcgs}. Point counts are in thousands.}
\label{tab:vdgs-pcgs}
\begin{tabular}{llrrrrr}
\toprule
Dataset & Method & PSNR (dB) & SSIM & LPIPS & Time (min) & Points (K) \\
\midrule
Mip-NeRF 360     & PCGS & 28.01 & 0.8260 & 0.1890 & 21.00 & 2,500 \\
                 & VDGS & 27.95 & 0.8274 & 0.2192 & 1.75 & 450 \\
Tanks and Temples & PCGS & 24.40 & 0.8600 & 0.1500 & 13.00 & 1,500 \\
                 & VDGS & 24.39 & 0.8629 & 0.1698 & 1.25 & 375 \\
Deep Blending    & PCGS & 30.04 & 0.9070 & 0.2430 & 18.00 & 1,750 \\
                 & VDGS & 30.32 & 0.9142 & 0.2447 & 1.24 & 375 \\
\bottomrule
\end{tabular}
\end{table}

PCGS reports lower LPIPS on all three datasets. On Mip-NeRF 360, PCGS uses 2.50 million Gaussians and achieves 0.06\,dB higher PSNR than VDGS, which uses 0.45 million.
\FloatBarrier

%% file: sections/appendix_results.tex
\section{Per-Scene Results}
\label{sec:vdgs-supplementary-results}

Table~\ref{tab:vdgs-scenes-main} reports quality, training time, and final Gaussian count for the complete systems on all 13 scenes.
Tables~\ref{tab:vdgs-scenes-criteria} and~\ref{tab:vdgs-scenes-conflict} give the results of the two ablations for each of the nine Mip-NeRF 360 scenes.
Table~\ref{tab:vdgs-guarded-scenes} gives per-scene differences for the two scores with protection and filling enabled. Final Gaussian counts are rounded to the nearest thousand.

\input{tables/scene_results}

%% file: tables/scene_results.tex

\begingroup
\setlength{\tabcolsep}{3pt}
\renewcommand{\arraystretch}{1.12}
\setlength{\LTleft}{\fill}
\setlength{\LTright}{\fill}
\begin{longtable}{@{}llrrrrr@{}}
\caption{Per-scene results of complete systems on 13 scenes. Training time is in minutes; final Gaussian counts are in thousands.}
\label{tab:vdgs-scenes-main} \\
\toprule
Scene & Method & PSNR$\uparrow$ & SSIM$\uparrow$ & LPIPS$\downarrow$ & Time$\downarrow$ & Count (K) \\
\midrule
\endfirsthead
\toprule
Scene & Method & PSNR$\uparrow$ & SSIM$\uparrow$ & LPIPS$\downarrow$ & Time$\downarrow$ & Count (K) \\
\midrule
\endhead
\multicolumn{7}{@{}l}{\textit{Mip-NeRF 360}} \\*
\addlinespace[2pt]
Bicycle & 3DGS-Accel & 25.27 & 0.7675 & 0.2076 & 16.03 & 4904 \\*
 & Taming-3DGS & 24.85 & 0.7187 & 0.2912 & 3.90 & 813 \\*
 & DashGS & 25.39 & 0.7708 & 0.2128 & 5.10 & 4253 \\*
 & Mini-Splatting2 & 25.26 & 0.7713 & 0.2215 & 1.45 & 672 \\*
 & FastGS & 24.83 & 0.7226 & 0.2967 & 1.53 & 482 \\*
 & SAD-GS & 25.21 & 0.7772 & 0.1923 & 1.05 & 5285 \\*
\rowcolor{VDGSRow}
 & VDGS & 25.66 & 0.7828 & 0.2214 & 1.67 & 600 \\
\addlinespace[2pt]
Flowers & 3DGS-Accel & 21.57 & 0.6050 & 0.3364 & 9.89 & 2901 \\*
 & Taming-3DGS & 21.10 & 0.5595 & 0.4043 & 3.27 & 575 \\*
 & DashGS & 21.94 & 0.6170 & 0.3282 & 3.70 & 2491 \\*
 & Mini-Splatting2 & 21.44 & 0.6130 & 0.3311 & 1.42 & 615 \\*
 & FastGS & 21.35 & 0.5752 & 0.3894 & 1.62 & 445 \\*
 & SAD-GS & 21.74 & 0.6263 & 0.2868 & 1.09 & 5140 \\*
\rowcolor{VDGSRow}
 & VDGS & 21.85 & 0.6226 & 0.3424 & 1.56 & 450 \\
\addlinespace[2pt]
Garden & 3DGS-Accel & 27.50 & 0.8683 & 0.1064 & 15.45 & 4155 \\*
 & Taming-3DGS & 27.49 & 0.8598 & 0.1245 & 7.22 & 1927 \\*
 & DashGS & 27.62 & 0.8638 & 0.1211 & 4.53 & 2828 \\*
 & Mini-Splatting2 & 26.87 & 0.8501 & 0.1418 & 1.77 & 727 \\*
 & FastGS & 27.32 & 0.8478 & 0.1574 & 2.07 & 660 \\*
 & SAD-GS & 27.19 & 0.8659 & 0.1045 & 1.16 & 4883 \\*
\rowcolor{VDGSRow}
 & VDGS & 27.51 & 0.8594 & 0.1365 & 1.91 & 600 \\
\addlinespace[2pt]
Stump & 3DGS-Accel & 26.67 & 0.7724 & 0.2157 & 13.36 & 4278 \\*
 & Taming-3DGS & 25.89 & 0.7314 & 0.2933 & 2.76 & 480 \\*
 & DashGS & 27.08 & 0.7840 & 0.2156 & 3.14 & 3466 \\*
 & Mini-Splatting2 & 27.10 & 0.7976 & 0.2053 & 1.34 & 671 \\*
 & FastGS & 26.52 & 0.7524 & 0.2816 & 1.35 & 350 \\*
 & SAD-GS & 26.39 & 0.7742 & 0.2041 & 0.91 & 4775 \\*
\rowcolor{VDGSRow}
 & VDGS & 27.31 & 0.8070 & 0.2032 & 1.65 & 600 \\
\addlinespace[2pt]
Treehill & 3DGS-Accel & 22.73 & 0.6360 & 0.3252 & 10.66 & 3254 \\*
 & Taming-3DGS & 22.90 & 0.6264 & 0.3809 & 3.78 & 785 \\*
 & DashGS & 23.04 & 0.6398 & 0.3203 & 4.23 & 3241 \\*
 & Mini-Splatting2 & 22.77 & 0.6522 & 0.3209 & 1.32 & 583 \\*
 & FastGS & 22.86 & 0.6081 & 0.4169 & 1.43 & 363 \\*
 & SAD-GS & 22.59 & 0.6418 & 0.2844 & 1.00 & 5060 \\*
\rowcolor{VDGSRow}
 & VDGS & 23.26 & 0.6597 & 0.3270 & 1.48 & 450 \\
\addlinespace[2pt]
Room & 3DGS-Accel & 31.65 & 0.9216 & 0.2201 & 6.68 & 1299 \\*
 & Taming-3DGS & 31.46 & 0.9104 & 0.2507 & 3.06 & 225 \\*
 & DashGS & 31.80 & 0.9165 & 0.2335 & 2.80 & 1033 \\*
 & Mini-Splatting2 & 31.43 & 0.9242 & 0.2096 & 2.00 & 524 \\*
 & FastGS & 31.76 & 0.9140 & 0.2421 & 1.58 & 213 \\*
 & SAD-GS & 31.19 & 0.9236 & 0.2059 & 0.91 & 1765 \\*
\rowcolor{VDGSRow}
 & VDGS & 32.15 & 0.9258 & 0.2142 & 1.50 & 300 \\
\addlinespace[2pt]
Counter & 3DGS-Accel & 29.12 & 0.9099 & 0.2014 & 6.87 & 1081 \\*
 & Taming-3DGS & 29.03 & 0.9030 & 0.2195 & 3.70 & 311 \\*
 & DashGS & 29.00 & 0.9043 & 0.2114 & 2.87 & 791 \\*
 & Mini-Splatting2 & 28.63 & 0.9090 & 0.1945 & 2.29 & 549 \\*
 & FastGS & 29.09 & 0.9015 & 0.2212 & 1.81 & 212 \\*
 & SAD-GS & 28.72 & 0.9112 & 0.1891 & 1.04 & 1691 \\*
\rowcolor{VDGSRow}
 & VDGS & 29.28 & 0.9114 & 0.2012 & 1.76 & 300 \\
\addlinespace[2pt]
Kitchen & 3DGS-Accel & 31.50 & 0.9283 & 0.1265 & 9.33 & 1599 \\*
 & Taming-3DGS & 31.38 & 0.9243 & 0.1393 & 4.57 & 482 \\*
 & DashGS & 31.44 & 0.9213 & 0.1421 & 4.37 & 1256 \\*
 & Mini-Splatting2 & 31.38 & 0.9301 & 0.1258 & 2.56 & 604 \\*
 & FastGS & 31.79 & 0.9252 & 0.1368 & 2.41 & 392 \\*
 & SAD-GS & 30.78 & 0.9294 & 0.1259 & 1.09 & 1576 \\*
\rowcolor{VDGSRow}
 & VDGS & 32.16 & 0.9328 & 0.1233 & 2.09 & 450 \\
\addlinespace[2pt]
Bonsai & 3DGS-Accel & 32.26 & 0.9419 & 0.2072 & 5.88 & 1075 \\*
 & Taming-3DGS & 32.22 & 0.9381 & 0.2209 & 3.69 & 413 \\*
 & DashGS & 32.05 & 0.9402 & 0.2097 & 2.63 & 842 \\*
 & Mini-Splatting2 & 31.70 & 0.9442 & 0.1951 & 2.17 & 597 \\*
 & FastGS & 32.20 & 0.9393 & 0.2157 & 1.81 & 279 \\*
 & SAD-GS & 31.46 & 0.9430 & 0.1966 & 0.94 & 1686 \\*
\rowcolor{VDGSRow}
 & VDGS & 32.37 & 0.9448 & 0.2036 & 2.09 & 300 \\
\addlinespace[4pt]
\multicolumn{7}{@{}l}{\textit{Tanks and Temples}} \\*
\addlinespace[2pt]
Truck & 3DGS-Accel & 25.49 & 0.8853 & 0.1430 & 7.88 & 2054 \\*
 & Taming-3DGS & 25.35 & 0.8704 & 0.1817 & 2.12 & 272 \\*
 & DashGS & 25.84 & 0.8853 & 0.1525 & 2.66 & 1401 \\*
 & Mini-Splatting2 & 25.03 & 0.8766 & 0.1492 & 1.22 & 348 \\*
 & FastGS & 25.80 & 0.8774 & 0.1778 & 1.33 & 253 \\*
 & SAD-GS & 25.44 & 0.8911 & 0.1126 & 1.71 & 3014 \\*
\rowcolor{VDGSRow}
 & VDGS & 26.20 & 0.8931 & 0.1356 & 1.38 & 450 \\
\addlinespace[2pt]
Train & 3DGS-Accel & 22.20 & 0.8223 & 0.1964 & 5.59 & 1089 \\*
 & Taming-3DGS & 22.77 & 0.8115 & 0.2284 & 2.60 & 365 \\*
 & DashGS & 22.28 & 0.8169 & 0.2107 & 3.08 & 1000 \\*
 & Mini-Splatting2 & 21.41 & 0.8078 & 0.2217 & 1.31 & 362 \\*
 & FastGS & 22.60 & 0.8084 & 0.2419 & 1.42 & 230 \\*
 & SAD-GS & 21.77 & 0.8243 & 0.1812 & 1.47 & 2240 \\*
\rowcolor{VDGSRow}
 & VDGS & 22.59 & 0.8327 & 0.2040 & 1.12 & 300 \\
\addlinespace[4pt]
\multicolumn{7}{@{}l}{\textit{Deep Blending}} \\*
\addlinespace[2pt]
Dr Johnson & 3DGS-Accel & 29.53 & 0.9062 & 0.2396 & 10.37 & 3103 \\*
 & Taming-3DGS & 29.33 & 0.9003 & 0.2719 & 2.71 & 404 \\*
 & DashGS & 29.69 & 0.9060 & 0.2505 & 2.67 & 2543 \\*
 & Mini-Splatting2 & 29.78 & 0.9113 & 0.2405 & 1.57 & 811 \\*
 & FastGS & 29.57 & 0.9015 & 0.2753 & 1.35 & 252 \\*
 & SAD-GS & 29.37 & 0.9078 & 0.2444 & 0.79 & 2119 \\*
\rowcolor{VDGSRow}
 & VDGS & 29.86 & 0.9123 & 0.2435 & 1.35 & 450 \\
\addlinespace[2pt]
Playroom & 3DGS-Accel & 30.20 & 0.9093 & 0.2451 & 6.88 & 1846 \\*
 & Taming-3DGS & 30.04 & 0.9057 & 0.2805 & 2.00 & 185 \\*
 & DashGS & 30.67 & 0.9097 & 0.2531 & 2.01 & 1360 \\*
 & Mini-Splatting2 & 30.69 & 0.9150 & 0.2466 & 1.25 & 487 \\*
 & FastGS & 30.76 & 0.9117 & 0.2679 & 1.20 & 181 \\*
 & SAD-GS & 30.55 & 0.9140 & 0.2384 & 0.65 & 1567 \\*
\rowcolor{VDGSRow}
 & VDGS & 30.79 & 0.9160 & 0.2459 & 1.12 & 300 \\
\bottomrule
\end{longtable}
\endgroup

\begingroup
\setlength{\tabcolsep}{3pt}
\renewcommand{\arraystretch}{1.12}
\setlength{\LTleft}{\fill}
\setlength{\LTright}{\fill}
\begin{longtable}{@{}llrrrrr@{}}
\caption{Per-scene densification-decision results on nine Mip-NeRF 360 scenes. Training time is in minutes; final Gaussian counts are in thousands. SteepGS retains its own split geometry.}
\label{tab:vdgs-scenes-criteria} \\
\toprule
Scene & Method & PSNR$\uparrow$ & SSIM$\uparrow$ & LPIPS$\downarrow$ & Time$\downarrow$ & Count (K) \\
\midrule
\endfirsthead
\toprule
Scene & Method & PSNR$\uparrow$ & SSIM$\uparrow$ & LPIPS$\downarrow$ & Time$\downarrow$ & Count (K) \\
\midrule
\endhead
\multicolumn{7}{@{}l}{\textit{Mip-NeRF 360}} \\*
\addlinespace[2pt]
Bicycle & SteepGS & 23.61 & 0.6057 & 0.4053 & 2.46 & 599 \\*
 & 3DGS & 24.14 & 0.6373 & 0.3870 & 1.14 & 600 \\*
 & TamingGS criterion & 24.62 & 0.6854 & 0.3367 & 1.47 & 600 \\*
 & AbsGS & 24.58 & 0.6937 & 0.3313 & 1.16 & 600 \\*
 & EAS & 25.17 & 0.7412 & 0.2690 & 1.43 & 600 \\*
 & FastGS gate & 24.77 & 0.7067 & 0.3197 & 1.26 & 600 \\*
\rowcolor{VDGSRow}
 & VDGS & 25.36 & 0.7570 & 0.2554 & 1.33 & 600 \\
\addlinespace[2pt]
Flowers & SteepGS & 19.68 & 0.4433 & 0.5138 & 2.46 & 450 \\*
 & 3DGS & 19.99 & 0.4699 & 0.4902 & 1.01 & 450 \\*
 & TamingGS criterion & 20.94 & 0.5408 & 0.4210 & 1.38 & 450 \\*
 & AbsGS & 20.75 & 0.5264 & 0.4381 & 1.10 & 450 \\*
 & EAS & 21.34 & 0.5816 & 0.3683 & 1.36 & 450 \\*
 & FastGS gate & 20.88 & 0.5369 & 0.4271 & 1.18 & 450 \\*
\rowcolor{VDGSRow}
 & VDGS & 21.57 & 0.5967 & 0.3669 & 1.25 & 450 \\
\addlinespace[2pt]
Garden & SteepGS & 25.64 & 0.7611 & 0.2678 & 2.60 & 599 \\*
 & 3DGS & 26.13 & 0.7794 & 0.2540 & 1.22 & 600 \\*
 & TamingGS criterion & 26.79 & 0.8186 & 0.1996 & 1.58 & 600 \\*
 & AbsGS & 26.68 & 0.8149 & 0.2095 & 1.32 & 600 \\*
 & EAS & 26.86 & 0.8289 & 0.1744 & 1.60 & 600 \\*
 & FastGS gate & 26.89 & 0.8255 & 0.1930 & 1.45 & 600 \\*
\rowcolor{VDGSRow}
 & VDGS & 27.02 & 0.8381 & 0.1651 & 1.50 & 600 \\
\addlinespace[2pt]
Stump & SteepGS & 24.05 & 0.6218 & 0.4035 & 2.34 & 599 \\*
 & 3DGS & 24.98 & 0.6708 & 0.3718 & 1.05 & 600 \\*
 & TamingGS criterion & 26.15 & 0.7356 & 0.2939 & 1.36 & 600 \\*
 & AbsGS & 25.95 & 0.7241 & 0.3171 & 1.12 & 600 \\*
 & EAS & 26.75 & 0.7785 & 0.2302 & 1.39 & 600 \\*
 & FastGS gate & 26.33 & 0.7475 & 0.2886 & 1.22 & 600 \\*
\rowcolor{VDGSRow}
 & VDGS & 27.01 & 0.7897 & 0.2262 & 1.29 & 600 \\
\addlinespace[2pt]
Treehill & SteepGS & 22.59 & 0.5668 & 0.4680 & 2.45 & 450 \\*
 & 3DGS & 22.74 & 0.5823 & 0.4528 & 1.04 & 450 \\*
 & TamingGS criterion & 23.03 & 0.6114 & 0.4132 & 1.35 & 450 \\*
 & AbsGS & 22.94 & 0.6028 & 0.4247 & 1.10 & 450 \\*
 & EAS & 22.99 & 0.6319 & 0.3657 & 1.31 & 450 \\*
 & FastGS gate & 22.94 & 0.6071 & 0.4188 & 1.18 & 450 \\*
\rowcolor{VDGSRow}
 & VDGS & 23.10 & 0.6456 & 0.3530 & 1.21 & 450 \\
\addlinespace[2pt]
Room & SteepGS & 30.66 & 0.9033 & 0.2621 & 3.09 & 299 \\*
 & 3DGS & 31.76 & 0.9118 & 0.2494 & 1.22 & 300 \\*
 & TamingGS criterion & 31.93 & 0.9154 & 0.2426 & 1.66 & 300 \\*
 & AbsGS & 31.86 & 0.9156 & 0.2399 & 1.29 & 300 \\*
 & EAS & 31.93 & 0.9198 & 0.2290 & 1.48 & 300 \\*
 & FastGS gate & 32.03 & 0.9179 & 0.2353 & 1.42 & 300 \\*
\rowcolor{VDGSRow}
 & VDGS & 32.10 & 0.9210 & 0.2263 & 1.32 & 300 \\
\addlinespace[2pt]
Counter & SteepGS & 28.17 & 0.8899 & 0.2422 & 3.29 & 300 \\*
 & 3DGS & 28.69 & 0.8987 & 0.2286 & 1.37 & 300 \\*
 & TamingGS criterion & 28.96 & 0.9030 & 0.2207 & 1.76 & 300 \\*
 & AbsGS & 28.93 & 0.9017 & 0.2218 & 1.44 & 300 \\*
 & EAS & 29.13 & 0.9062 & 0.2123 & 1.68 & 300 \\*
 & FastGS gate & 29.09 & 0.9041 & 0.2172 & 1.60 & 300 \\*
\rowcolor{VDGSRow}
 & VDGS & 29.09 & 0.9056 & 0.2137 & 1.50 & 300 \\
\addlinespace[2pt]
Kitchen & SteepGS & 30.57 & 0.9167 & 0.1526 & 3.77 & 449 \\*
 & 3DGS & 31.30 & 0.9217 & 0.1446 & 1.60 & 450 \\*
 & TamingGS criterion & 31.71 & 0.9247 & 0.1391 & 1.97 & 450 \\*
 & AbsGS & 31.66 & 0.9255 & 0.1364 & 1.68 & 450 \\*
 & EAS & 31.64 & 0.9270 & 0.1354 & 1.92 & 450 \\*
 & FastGS gate & 31.83 & 0.9275 & 0.1329 & 1.84 & 450 \\*
\rowcolor{VDGSRow}
 & VDGS & 31.84 & 0.9284 & 0.1310 & 1.76 & 450 \\
\addlinespace[2pt]
Bonsai & SteepGS & 30.48 & 0.9232 & 0.2521 & 3.32 & 300 \\*
 & 3DGS & 31.52 & 0.9328 & 0.2359 & 1.34 & 300 \\*
 & TamingGS criterion & 31.87 & 0.9361 & 0.2277 & 1.66 & 300 \\*
 & AbsGS & 31.67 & 0.9352 & 0.2286 & 1.36 & 300 \\*
 & EAS & 31.86 & 0.9362 & 0.2255 & 1.51 & 300 \\*
 & FastGS gate & 31.78 & 0.9355 & 0.2271 & 1.47 & 300 \\*
\rowcolor{VDGSRow}
 & VDGS & 31.94 & 0.9389 & 0.2206 & 1.42 & 300 \\
\bottomrule
\end{longtable}
\endgroup

\begingroup
\setlength{\tabcolsep}{3pt}
\renewcommand{\arraystretch}{1.12}
\setlength{\LTleft}{\fill}
\setlength{\LTright}{\fill}
\begin{longtable}{@{}llrrrrr@{}}
\caption{Per-scene scoring ablation under a common candidate pipeline on nine Mip-NeRF 360 scenes. Training time is in minutes; final Gaussian counts are in thousands. Full VDGS adds demand protection and deficit filling.}
\label{tab:vdgs-scenes-conflict} \\
\toprule
Scene & Method & PSNR$\uparrow$ & SSIM$\uparrow$ & LPIPS$\downarrow$ & Time$\downarrow$ & Count (K) \\
\midrule
\endfirsthead
\toprule
Scene & Method & PSNR$\uparrow$ & SSIM$\uparrow$ & LPIPS$\downarrow$ & Time$\downarrow$ & Count (K) \\
\midrule
\endhead
\multicolumn{7}{@{}l}{\textit{Mip-NeRF 360}} \\*
\addlinespace[2pt]
Bicycle & Parent ABS & 24.81 & 0.7146 & 0.3088 & 1.23 & 600 \\*
 & GDAGS GCR & 24.80 & 0.7170 & 0.3041 & 1.25 & 600 \\*
 & DC4GS DCC & 24.82 & 0.7166 & 0.3058 & 1.25 & 600 \\*
 & Mean $HC$ & 24.78 & 0.7198 & 0.3021 & 1.21 & 600 \\*
 & Accumulated Parent ABS & 25.34 & 0.7516 & 0.2647 & 1.38 & 600 \\*
 & Accumulated $HC$ & 25.34 & 0.7575 & 0.2548 & 1.33 & 600 \\*
\rowcolor{VDGSRow}
 & VDGS & 25.36 & 0.7570 & 0.2554 & 1.33 & 600 \\
\addlinespace[2pt]
Flowers & Parent ABS & 20.96 & 0.5438 & 0.4189 & 1.14 & 450 \\*
 & GDAGS GCR & 20.98 & 0.5461 & 0.4158 & 1.16 & 450 \\*
 & DC4GS DCC & 20.96 & 0.5458 & 0.4168 & 1.17 & 450 \\*
 & Mean $HC$ & 21.10 & 0.5612 & 0.4017 & 1.14 & 450 \\*
 & Accumulated Parent ABS & 21.59 & 0.5967 & 0.3680 & 1.29 & 450 \\*
 & Accumulated $HC$ & 21.56 & 0.5961 & 0.3665 & 1.25 & 450 \\*
\rowcolor{VDGSRow}
 & VDGS & 21.57 & 0.5967 & 0.3669 & 1.25 & 450 \\
\addlinespace[2pt]
Garden & Parent ABS & 26.93 & 0.8288 & 0.1872 & 1.40 & 600 \\*
 & GDAGS GCR & 26.90 & 0.8285 & 0.1851 & 1.43 & 600 \\*
 & DC4GS DCC & 26.96 & 0.8307 & 0.1840 & 1.43 & 600 \\*
 & Mean $HC$ & 26.95 & 0.8328 & 0.1796 & 1.38 & 600 \\*
 & Accumulated Parent ABS & 26.95 & 0.8355 & 0.1688 & 1.54 & 600 \\*
 & Accumulated $HC$ & 26.98 & 0.8381 & 0.1640 & 1.51 & 600 \\*
\rowcolor{VDGSRow}
 & VDGS & 27.02 & 0.8381 & 0.1651 & 1.50 & 600 \\
\addlinespace[2pt]
Stump & Parent ABS & 26.30 & 0.7479 & 0.2847 & 1.20 & 600 \\*
 & GDAGS GCR & 26.26 & 0.7471 & 0.2850 & 1.21 & 600 \\*
 & DC4GS DCC & 26.33 & 0.7489 & 0.2837 & 1.22 & 600 \\*
 & Mean $HC$ & 26.36 & 0.7527 & 0.2768 & 1.19 & 600 \\*
 & Accumulated Parent ABS & 27.04 & 0.7905 & 0.2255 & 1.31 & 600 \\*
 & Accumulated $HC$ & 26.98 & 0.7905 & 0.2242 & 1.29 & 600 \\*
\rowcolor{VDGSRow}
 & VDGS & 27.01 & 0.7897 & 0.2262 & 1.29 & 600 \\
\addlinespace[2pt]
Treehill & Parent ABS & 23.05 & 0.6168 & 0.4046 & 1.15 & 450 \\*
 & GDAGS GCR & 22.99 & 0.6179 & 0.4019 & 1.17 & 450 \\*
 & DC4GS DCC & 23.09 & 0.6176 & 0.4022 & 1.18 & 450 \\*
 & Mean $HC$ & 23.04 & 0.6185 & 0.4007 & 1.14 & 450 \\*
 & Accumulated Parent ABS & 23.17 & 0.6474 & 0.3541 & 1.24 & 450 \\*
 & Accumulated $HC$ & 23.13 & 0.6460 & 0.3525 & 1.21 & 450 \\*
\rowcolor{VDGSRow}
 & VDGS & 23.10 & 0.6456 & 0.3530 & 1.21 & 450 \\
\addlinespace[2pt]
Room & Parent ABS & 31.97 & 0.9190 & 0.2324 & 1.33 & 300 \\*
 & GDAGS GCR & 32.01 & 0.9198 & 0.2289 & 1.34 & 300 \\*
 & DC4GS DCC & 32.01 & 0.9192 & 0.2315 & 1.36 & 300 \\*
 & Mean $HC$ & 31.99 & 0.9197 & 0.2288 & 1.30 & 300 \\*
 & Accumulated Parent ABS & 32.02 & 0.9208 & 0.2265 & 1.37 & 300 \\*
 & Accumulated $HC$ & 32.01 & 0.9219 & 0.2233 & 1.32 & 300 \\*
\rowcolor{VDGSRow}
 & VDGS & 32.10 & 0.9210 & 0.2263 & 1.32 & 300 \\
\addlinespace[2pt]
Counter & Parent ABS & 29.07 & 0.9044 & 0.2164 & 1.49 & 300 \\*
 & GDAGS GCR & 29.10 & 0.9046 & 0.2149 & 1.52 & 300 \\*
 & DC4GS DCC & 29.10 & 0.9047 & 0.2154 & 1.53 & 300 \\*
 & Mean $HC$ & 29.04 & 0.9052 & 0.2137 & 1.47 & 300 \\*
 & Accumulated Parent ABS & 29.09 & 0.9070 & 0.2113 & 1.58 & 300 \\*
 & Accumulated $HC$ & 29.07 & 0.9074 & 0.2097 & 1.55 & 300 \\*
\rowcolor{VDGSRow}
 & VDGS & 29.09 & 0.9056 & 0.2137 & 1.50 & 300 \\
\addlinespace[2pt]
Kitchen & Parent ABS & 31.76 & 0.9283 & 0.1310 & 1.77 & 450 \\*
 & GDAGS GCR & 31.80 & 0.9284 & 0.1299 & 1.79 & 450 \\*
 & DC4GS DCC & 31.78 & 0.9284 & 0.1305 & 1.79 & 450 \\*
 & Mean $HC$ & 31.70 & 0.9285 & 0.1302 & 1.76 & 450 \\*
 & Accumulated Parent ABS & 31.43 & 0.9270 & 0.1343 & 1.81 & 450 \\*
 & Accumulated $HC$ & 31.27 & 0.9265 & 0.1351 & 1.79 & 450 \\*
\rowcolor{VDGSRow}
 & VDGS & 31.84 & 0.9284 & 0.1310 & 1.76 & 450 \\
\addlinespace[2pt]
Bonsai & Parent ABS & 31.79 & 0.9360 & 0.2268 & 1.39 & 300 \\*
 & GDAGS GCR & 31.79 & 0.9363 & 0.2250 & 1.39 & 300 \\*
 & DC4GS DCC & 31.79 & 0.9363 & 0.2257 & 1.40 & 300 \\*
 & Mean $HC$ & 31.80 & 0.9365 & 0.2252 & 1.37 & 300 \\*
 & Accumulated Parent ABS & 31.98 & 0.9385 & 0.2210 & 1.43 & 300 \\*
 & Accumulated $HC$ & 31.97 & 0.9389 & 0.2202 & 1.41 & 300 \\*
\rowcolor{VDGSRow}
 & VDGS & 31.94 & 0.9389 & 0.2206 & 1.42 & 300 \\
\bottomrule
\end{longtable}
\endgroup